\documentclass[11pt]{article}

\usepackage[T1]{fontenc}
\usepackage[utf8]{inputenc}
\usepackage{lmodern}
\usepackage[a4paper,margin=2.5cm]{geometry}
\usepackage{microtype}
\usepackage{amsmath}
\usepackage{booktabs}
\usepackage{tabularx}
\usepackage{array}
\usepackage{xcolor}
\usepackage{graphicx}
\usepackage{tikz}
\usetikzlibrary{positioning,arrows.meta,fit}
\usepackage[numbers,sort&compress]{natbib}
\usepackage[hidelinks]{hyperref}

\newcolumntype{Y}{>{\raggedright\arraybackslash}X}

\title{Deploying an Unsupervised Household-Energy Anomaly Detector\\on a Raspberry Pi~5: Measured Costs and an Audit of Claims Against Code}

\author{Abiola Tolulope Babatunde\\
University of Wales Trinity Saint David, United Kingdom\\
\texttt{a.babatunde@uwtsd.ac.uk}}

\date{}

\begin{document}
\maketitle

\begin{abstract}
Smart-Lite Insight is an open-source system that trains an Isolation Forest on 42 features engineered from minute-level household electricity readings, serves it through an authenticated REST API on a Raspberry Pi~5, and exports a 48-slot half-hourly base-load profile for downstream schedulers. We report three kinds of evidence. First, on-device cost: scoring a 24-hour batch of 1{,}440 one-minute readings, of which 721 receive scores after feature warm-up, took 60~ms at the median and 65~ms at the 95th percentile over 50 runs, with peak resident memory of 238~MB. Second, a labelled check on synthetic data from the project's replayer: out of sample, at default settings and over five seeds, Isolation Forest reached a mean average precision of 0.54 against a base rate of 0.9\%, and Local Outlier Factor in novelty mode reached 0.05 while flagging 6.6\% of test readings against a nominal 1\%. A one-line rolling z-score of active power reached 0.91, so these synthetic anomalies do not justify a learned detector. Third, an audit of the project's own claims against its code, which found eight security issues and eight discrepancies between documentation and code or evidence. Among them, the API served a different model from the documented one, a reported LOF flag rate came from in-sample scoring, and lag and rolling features are computed across gaps in the data; the last of these was found while preparing this paper and is not yet fixed. We state what the evidence does not support: the device measurements used synthetic data, the training data come from one French household recorded in 2006--2010, and there is no detection result on labelled anomalies in real data.
\end{abstract}

\section{Introduction}

Minute-level electricity data from a single home can reveal faults, waste and unusual use, and they can also feed schedulers that shift flexible appliances to cheaper or cleaner periods. Running the analysis on a small computer in the home keeps the raw readings local. Published work on this setting often reports a model's accuracy on a benchmark and a latency figure on an embedded board~\cite{utomo2020multitiered,reis2025edge}. It reports less often whether the deployed system did what its documentation said it did.

This paper describes Smart-Lite Insight~\cite{smartlite2026repo}, a household-energy anomaly detector built for a Raspberry Pi~5 (8~GB). The system ingests the UCI Individual Household Electric Power Consumption data~\cite{hebrail2012uci}, engineers 42 features, trains an Isolation Forest~\cite{liu2008isolation}, and serves scores through a FastAPI service with key authentication, rate limiting and integrity-checked model loading. It also computes a half-hourly base-load profile in a versioned JSON schema, intended as an input to a mixed-integer scheduler such as the one evaluated in EcoHome~\cite{jonah2026ecohome}.

The contributions are as follows.

\begin{enumerate}
  \item A description of the system and its interfaces, with the source at a fixed commit (\texttt{c363a10}) under the MIT licence (Section~\ref{sec:system}).
  \item Measured cost of the API on the target hardware: latency, peak memory and temperature, with the conditions under which they hold (Section~\ref{sec:device}).
  \item A labelled out-of-sample check on synthetic data that compares Isolation Forest with Local Outlier Factor (LOF)~\cite{breunig2000lof} and with a rolling z-score, and quantifies a known LOF pitfall on this pipeline (Section~\ref{sec:synthetic}).
  \item An audit trail of eight security findings and eight discrepancies between documentation and code or evidence. Six of the discrepancies are fixed and traced to a commit and a regression test; two are open (Section~\ref{sec:audit}).
\end{enumerate}

We do not claim that the detector finds real faults in real homes. No labelled anomalies exist for the UCI household, and the on-device runs used synthetic readings. Section~\ref{sec:limits} sets out what follows from that.

\section{Related work}
\label{sec:related}

\paragraph{Anomaly detection in building energy data.}
Himeur et al.~\cite{himeur2021anomaly} review anomaly detection for building energy consumption and classify methods by algorithm, feature extraction, level of detection and computing platform. Two features of this setting shape our design. Labelled anomalies are rarely available for a single home, which favours unsupervised detectors. Sub-metering and load disaggregation~\cite{hart1992nilm} give appliance-level context that whole-home readings lack. The UCI dataset~\cite{hebrail2012uci} provides three sub-metered channels alongside total active power, which our base-load estimator uses (Section~\ref{sec:baseload}).

\paragraph{Detectors.}
Isolation Forest isolates points with random axis-parallel splits and scores them by mean path length; its authors report linear time complexity with a low constant and low memory use~\cite{liu2008isolation}. LOF compares the local density of a point with that of its $k$ nearest neighbours~\cite{breunig2000lof}, so its cost is dominated by neighbour queries. In scikit-learn~\cite{pedregosa2011sklearn}, LOF fitted with \texttt{novelty=True} may score only data not used in fitting; the user guide warns that calling \texttt{predict} or \texttt{decision\_function} on the training set gives wrong results~\cite{sklearn2025novelty}. Section~\ref{sec:audit} shows that this project fell into exactly that case.

\paragraph{Edge deployments.}
Utomo and Hsiung~\cite{utomo2020multitiered} compare several detectors for smart-meter data across edge, fog and cloud tiers and report latency and file size on a Raspberry Pi. Reis and Ser\^odio~\cite{reis2025edge} combine Isolation Forest with an LSTM autoencoder for smart-home sensor data and report inference below 50~ms on a Raspberry Pi and a Jetson Nano. Both studies report detection performance alongside on-device cost; this paper adds a security and documentation audit of a deployed service, and its labelled evaluation is limited to synthetic data.

\paragraph{Engineering and assurance of ML systems.}
Sculley et al.~\cite{sculley2015debt} describe how ML systems accumulate debt at the system level through undeclared consumers, configuration and data dependencies. Breck et al.~\cite{breck2017mltestscore} propose 28 tests and monitoring checks for production readiness. Several of our findings are instances of the risks they name: a configuration fallback that changed the served model, and a data-preparation step that silently altered features. Serialised models are also an attack surface. Zhao et al.~\cite{zhao2024models} found 91 malicious models among more than 705{,}000 scanned on a public model hub, and Kellas et al.~\cite{kellas2025pickleball} enforce safe loading policies for pickle-based models. Our system loads \texttt{joblib} files, which unpickle, so it verifies a recorded SHA-256 digest before loading and refuses the model when none is recorded.

\paragraph{Downstream scheduling.}
EcoHome~\cite{jonah2026ecohome} evaluates large language model agents as a natural-language interface to multi-appliance home energy scheduling, against a mixed-integer optimiser. The author of the present paper is a co-author of that preprint. Smart-Lite Insight is designed to supply its inflexible base load; the two systems have not yet been run together, and this paper reports no joint results.

\section{System}
\label{sec:system}

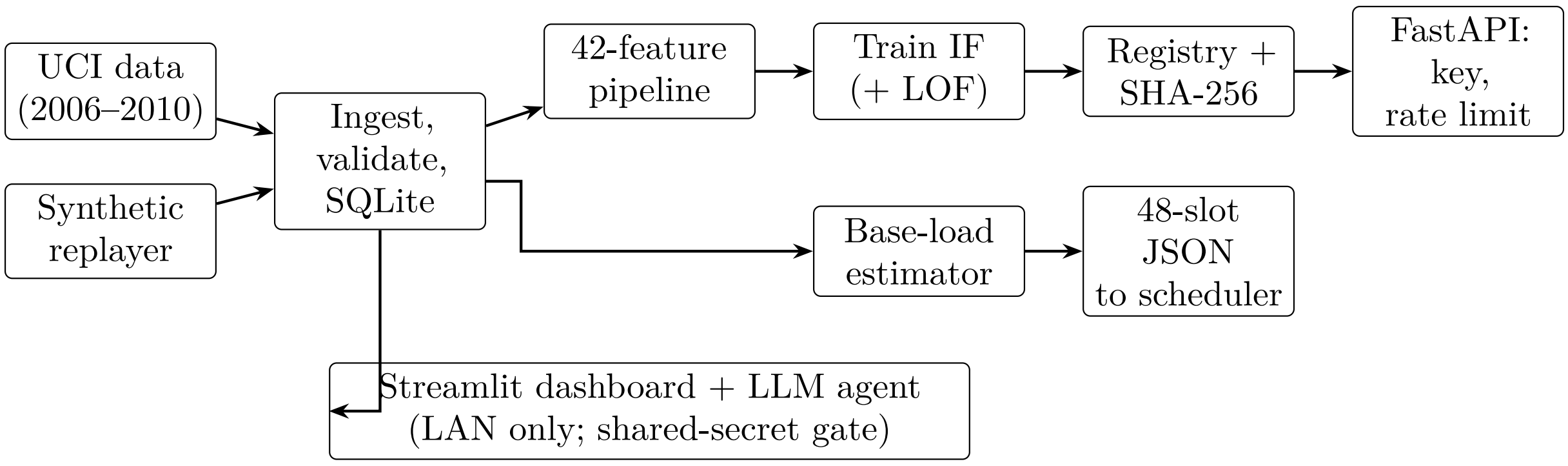
\begin{figure}[t]
\centering
\resizebox{\linewidth}{!}{\begin{tikzpicture}[
  box/.style={draw, rounded corners=2pt, align=center, font=\small, minimum height=9mm, text width=19mm, inner sep=3pt},
  arr/.style={-{Stealth[length=2mm]}, thick}]
\node[box] (uci) at (0,0.7) {UCI data\\(2006--2010)};
\node[box] (syn) at (0,-0.7) {Synthetic\\replayer};
\node[box] (db) at (2.7,0) {Ingest,\\validate, SQLite};
\node[box] (feat) at (5.4,0.9) {42-feature\\pipeline};
\node[box] (train) at (8.1,0.9) {Train IF\\(+ LOF)};
\node[box] (reg) at (10.8,0.9) {Registry +\\SHA-256};
\node[box] (api) at (13.5,0.9) {FastAPI: key,\\rate limit};
\node[box] (base) at (8.1,-0.9) {Base-load\\estimator};
\node[box] (sched) at (10.8,-0.9) {48-slot JSON\\to scheduler};
\node[box, text width=62mm] (dash) at (5.4,-2.5) {Streamlit dashboard + LLM agent\\(LAN only; shared-secret gate)};
\draw[arr] (uci) -- (db); \draw[arr] (syn) -- (db);
\draw[arr] (db) -- (feat); \draw[arr] (feat) -- (train); \draw[arr] (train) -- (reg); \draw[arr] (reg) -- (api);
\draw[arr] (db.east) ++(0,-0.2) -- ++(0.35,0) |- (base.west);
\draw[arr] (base) -- (sched);
\draw[arr] (db.south) |- (dash.west);
\end{tikzpicture}}
\caption{Components of Smart-Lite Insight at commit \texttt{c363a10}. Only the API is exposed beyond the local network, through a Cloudflare tunnel. The dashboard reads SQLite directly and is kept on the LAN.}
\label{fig:arch}
\end{figure}

Figure~\ref{fig:arch} shows the components. All code is Python; the stack runs under Docker Compose.

\subsection{Data}
The UCI dataset contains 2{,}075{,}259 one-minute readings from one house in Sceaux, France, recorded between December 2006 and November 2010, with about 1.25\% of rows missing~\cite{hebrail2012uci}. Each reading has total active and reactive power, voltage, current, and three sub-metered energy channels in watt-hours: kitchen (dishwasher, oven, microwave), laundry room (washing machine, tumble drier, refrigerator, a light) and water heater with air conditioning. After removing rows with missing values, 2{,}049{,}280 readings remain. A seeded replayer generates synthetic readings with a daily profile, weekday and weekend variation, Gaussian noise, and point anomalies injected with probability 0.01 per minute: 70\% are spikes of 2--5 times the expected load and 30\% are dropouts to 0--5\% of it.

\subsection{Features}
Table~\ref{tab:features} lists the 42 features. Lag, rolling and difference features use total active power. Rolling windows require at least half their length, so the 24-hour window produces no value for the first 719 minutes of any contiguous series, and those rows are dropped. This accounts exactly for the difference between the 2{,}049{,}280 readings and the 2{,}048{,}561 training rows recorded in the model registry. It also means that a 24-hour batch submitted to the API yields scores for its last 721 minutes only.

\begin{table}[t]
\centering
\small
\caption{The 42 model features.}
\label{tab:features}
\begin{tabularx}{\linewidth}{l r Y}
\toprule
Group & Count & Features \\
\midrule
Raw & 7 & active and reactive power, voltage, current, three sub-meter channels \\
Calendar & 10 & hour, day of week, month, weekend flag; sine and cosine of hour, day of week and month \\
Lags & 4 & active power 1, 5, 15 and 60 minutes earlier \\
Rolling & 12 & mean, standard deviation, minimum and maximum over 1, 6 and 24 hours \\
Rate of change & 3 & 1- and 5-minute differences; 1-minute percentage change \\
Sub-metering & 6 & sub-metered total, total energy per minute, metered ratio, share of each channel \\
\bottomrule
\end{tabularx}
\end{table}

\subsection{Models and registry}
Features are standardised with a scaler fitted on the training data. The served model is a scikit-learn Isolation Forest with 200 trees, the default subsample size of 256, contamination 0.01 and a fixed random seed. A LOF model with $k=20$, \texttt{novelty=True} and contamination 0.01 was trained for comparison and is not served. With contamination set, each model's flag rate on its own training data is about 1\% by construction, so neither training-set rate measures detection.

Each trained model is recorded in a JSON registry with its feature list, training date, sample count, score statistics and SHA-256 digests of the model and scaler files. The loader selects the entry marked \texttt{deployed}, verifies both digests in constant time before unpickling, and raises an error if a digest is missing or differs. Training appends an entry and never changes which entry is served.

\subsection{Serving and interfaces}
The API exposes six endpoints: an unauthenticated liveness check, and authenticated endpoints for model metadata, detailed health, batch scoring of up to 2{,}000 readings, time-series retrieval with optional scores, and the top anomalies in a range. The three compute-heavy endpoints are rate limited per client at 30, 20 and 10 requests per minute. Behind the tunnel, the limiter identifies clients by the \texttt{CF-Connecting-IP} header and falls back to the socket address. A Streamlit dashboard and a local LLM agent (Llama~3.1 8B through Ollama) with five read-only tools provide a natural-language view of the same data. The dashboard reads the database directly, so it is kept on the local network behind a shared-secret gate.

\subsection{Base-load profile}
\label{sec:baseload}
A scheduler that optimises flexible appliances needs the load it cannot move. The estimator computes, for every minute $t$,
\begin{equation}
  B_t = \max\!\left(0,\; P_t - \tfrac{60}{1000}\,(S^{(1)}_t + S^{(2)}_t)\right),
\end{equation}
where $P_t$ is total active power in kW and $S^{(1)}_t$, $S^{(2)}_t$ are the kitchen and laundry sub-meter readings in Wh per minute. It then averages $B_t$ within each of the 48 half-hour slots of the day and reports each slot as mean kW and as kWh (kW $\times$ 0.5). A fallback for homes without sub-meters uses the 25th percentile of total power per slot. The output validates against a JSON schema (\texttt{baseload-1.0}) with fixed slot count and non-negative values. Subtracting whole channels is an approximation: the laundry channel includes a refrigerator and a light, which are not flexible, so the estimate is biased low by their consumption.

\section{Evaluation design}
\label{sec:design}

\begin{figure}[t]
\centering
\resizebox{\linewidth}{!}{\begin{tikzpicture}[
  stp/.style={draw, rounded corners=2pt, align=center, font=\small, minimum height=11mm, text width=27mm, inner sep=3pt, fill=white},
  lane/.style={font=\small\bfseries, align=right, text width=24mm, anchor=east},
  res/.style={draw, rounded corners=2pt, align=center, font=\small, minimum height=11mm, text width=22mm, inner sep=3pt, fill=black!6},
  arr/.style={-{Stealth[length=2mm]}, thick}]
\foreach \y/\t in {0/{On-device\\measurement}, -1.7/{Synthetic\\labelled\\evaluation}, -3.4/{Audit of\\claims}} {\node[lane] at (-0.3,\y) {\t};}
\node[stp] (a1) at (1.7,0) {Deploy commit \texttt{62731d5} on Pi 5 (17 Aug 2026)};
\node[stp] (a2) at (5.0,0) {Seed 7 days of synthetic readings};
\node[stp] (a3) at (8.3,0) {Time 50 runs in process; read \texttt{VmHWM}, temperature};
\node[stp] (a4) at (11.6,0) {Check auth, rate limit and base-load schema};
\node[res] (a5) at (14.7,0) {Table~\ref{tab:device}};
\node[stp] (b1) at (1.7,-1.7) {Replayer: 5 seeds $\times$ 30 days, labels recorded};
\node[stp] (b2) at (5.0,-1.7) {42 features from repository code};
\node[stp] (b3) at (8.3,-1.7) {Fit on days 1--20; test on days 21--30};
\node[stp] (b4) at (11.6,-1.7) {IF, LOF, z-score: precision, recall, AP};
\node[res] (b5) at (14.7,-1.7) {Table~\ref{tab:synthetic}, Figures~\ref{fig:synthetic}--\ref{fig:spillover}};
\node[stp] (c1) at (1.7,-3.4) {Collect claims: README, registry, reports};
\node[stp] (c2) at (5.0,-3.4) {Check each against live code and evidence};
\node[stp] (c3) at (8.3,-3.4) {Record finding with severity};
\node[stp] (c4) at (11.6,-3.4) {Fix with a failing test first, or mark open};
\node[res] (c5) at (14.7,-3.4) {Tables~\ref{tab:security}--\ref{tab:discrepancies}};
\foreach \r in {a,b,c} {\draw[arr] (\r1)--(\r2); \draw[arr] (\r2)--(\r3); \draw[arr] (\r3)--(\r4); \draw[arr] (\r4)--(\r5);}
\end{tikzpicture}}
\caption{The three evidence streams. Grey boxes are where each stream's results are reported. The synthetic evaluation ran in a cloud container, not on the Pi.}
\label{fig:workflow}
\end{figure}
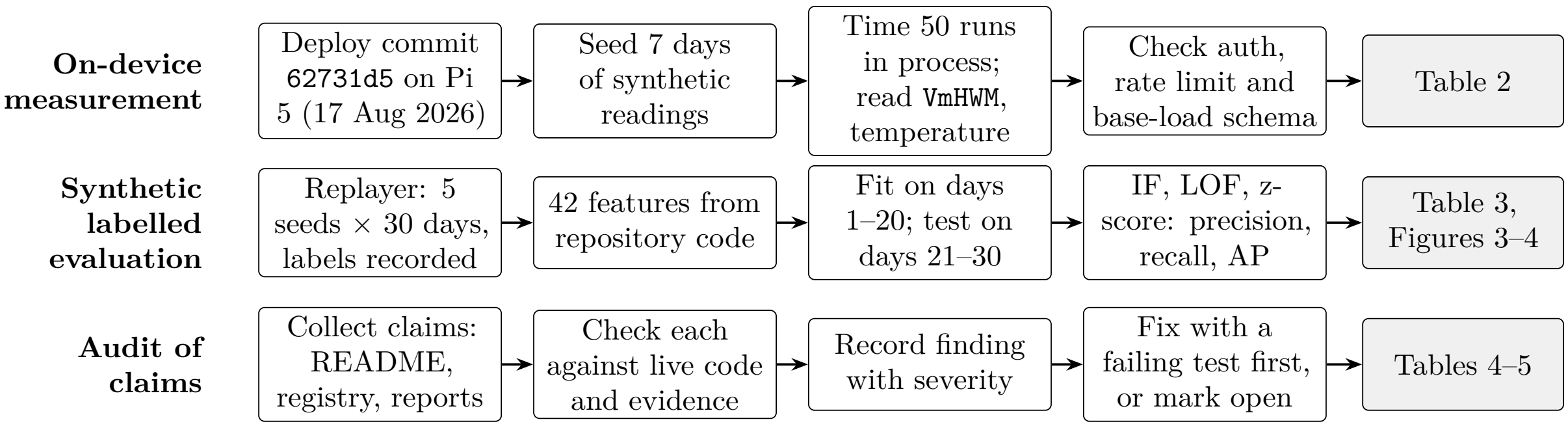

The evidence comes from three independent streams, shown in Figure~\ref{fig:workflow}. Each answers a different question and has its own limits: the device measurements show cost on the target hardware but use synthetic readings and no labels; the synthetic evaluation has labels but simple anomalies and runs off the device; the audit tests documented claims against code and evidence but measures nothing about detection.

\section{On-device measurements}
\label{sec:device}

\subsection{Setup}
The API ran on a Raspberry Pi~5 Model~B (revision~1.1; four Cortex-A76 cores at 2.4~GHz; 8~GB of RAM; microSD storage), cooled by a PWM fan on the board's fan header, under 64-bit Debian~13 (``trixie''). The Raspberry Pi kernel 6.18.39 was installed by a system upgrade at 16:51 on 17 August, replacing 6.12.62, a few hours before the measurements; the device's boot history from that day was not kept, so the measurements ran on one of these two kernels. Docker Engine 29.7.2 and Docker Compose 5.5.0 ran an image built from \texttt{python:3.11-slim} at commit \texttt{62731d5} on 17 August 2026, serving the UCI-trained Isolation Forest v1.0. Inside the container were Python 3.11.16, scikit-learn 1.9.0, NumPy 2.4.6, pandas 2.3.3, SciPy 1.17.1, joblib 1.5.3 and FastAPI 0.141.1. We read these versions on 4 December 2026 from the same container, which was created on 17 August and has not been rebuilt; the package log shows no operating-system update between 17 August and that day. The model and scaler files in the container match the SHA-256 digests in the registry. The repository pins dependency ranges, not exact versions, and has no lock file, so these are the versions resolved when the image was built. Ambient temperature was not measured during the session; the room in which the Pi ran is typically at 20--23\,$^\circ$C. The database held seven days of synthetic readings (10{,}080 rows). Latency is the in-process time for feature engineering plus scoring of a 24-hour batch: the first 1{,}440 readings of the synthetic site, timed with Python's \texttt{time.perf\_counter} over 50 iterations after one warm-up call, with nearest-rank percentiles. Model loading and the database read fall outside the timed region. The benchmark ran in its own Python process inside the API container, not in the server process; it was run inline on the day and is published unchanged as an ancillary file of this paper. Peak memory is \texttt{VmHWM} read from \texttt{/proc/1/status} inside the container, because the kernel command line disables the memory cgroup controller (\texttt{cgroup\_disable=memory}), so \texttt{docker stats} reports zero. Temperature is a single \texttt{vcgencmd measure\_temp} reading taken after the benchmark had finished, with the API idle (\texttt{docker stats} showed 0.05\% CPU at that moment); temperature under sustained load was not recorded.

\subsection{Results}
Table~\ref{tab:device} gives the measurements. The batch of 1{,}440 readings yields 721 scored rows after warm-up, so the per-scored-row cost is about 0.09~ms at the 95th percentile. The memory figure is the high-water mark of the uvicorn server process, which by then had served HTTP scoring requests with batches of the same size; it does not include the separate benchmark process. The latency figures exclude HTTP serialisation and the tunnel; a burst probe of the end-to-end path hit the rate limiter at 30 requests per minute, as designed, so no end-to-end distribution was recorded. The dashboard and the LLM were not profiled.

\begin{table}[t]
\centering
\small
\caption{API cost on a Raspberry Pi 5 (8 GB), one session on 17 August 2026.}
\label{tab:device}
\begin{tabular}{l r}
\toprule
Measure & Value \\
\midrule
Input batch / rows scored after warm-up & 1{,}440 / 721 \\
Latency, median & 60 ms \\
Latency, 95th percentile & 65 ms \\
Latency, maximum & 80 ms \\
Peak resident memory of API server process & 243{,}232 kB ($\approx$ 238 MB) \\
SoC temperature, idle, after the benchmark & 54.3\,$^\circ$C \\
\bottomrule
\end{tabular}
\end{table}

The same session confirmed the security controls on the device: the model loaded with the integrity check active, metadata requests without a key returned HTTP 403 through the tunnel, and a burst above 30 requests per minute returned HTTP 429. A base-load profile generated on the device validated against the schema, with a mean of 1.284~kW over 48 slots. That value describes the synthetic household and says nothing about a real one.

\section{Synthetic labelled evaluation}
\label{sec:synthetic}

\subsection{Method}
Because the UCI data carry no anomaly labels, we used the replayer to test whether the pipeline recovers known injected anomalies on data it was not fitted on. For each of five seeds (1--5) we generated 30 days of readings from 5 January 2026 at anomaly rate 0.01, recorded the injection label for each minute, built the 42 features with the repository code, and split by time: the first 20 days for fitting the scaler and models, the last 10 days for testing. Both detectors used the repository constructors with contamination 0.01. LOF scored test data with \texttt{predict} and \texttt{decision\_function}, which is the supported use in novelty mode. Neither detector was tuned: both used the repository's settings, so the comparison is between default configurations. Seeds, split and metrics were fixed before the single run reported here. We report precision, recall and $F_1$ for the anomaly class, average precision (AP) of the continuous scores, Cohen's $\kappa$ between the two detectors' test flags, and, on the training days, the LOF flag rate from \texttt{predict} against the rate from the fit-time outlier factors. Runs used Python 3.13, scikit-learn 1.9.1 and two CPU cores in a cloud container, not the Pi. Two further checks were added after seeing the results and are labelled as such below: a paired bootstrap of the difference in AP (1{,}000 resamples of test rows per seed), and a count of false positives that follow an injected anomaly. A third post-hoc addition, made after an internal review asked whether a learned model was needed at all, is a non-learned baseline: the absolute deviation of active power from its 1-hour rolling mean, divided by the 1-hour rolling standard deviation, flagged above the 99th percentile of its training-day values. All scripts and their per-seed output are ancillary files of this paper.

\subsection{Results}
Each test split held about 14{,}360 rows and 104--141 injected anomalies (base rate 0.9\%). Table~\ref{tab:synthetic} summarises the runs.

\begin{table}[t]
\centering
\small
\caption{Out-of-sample detection of injected anomalies, five seeds. Mean $\pm$ standard deviation, with range in brackets. The AP of a random scorer equals the base rate, 0.009. The z-score column was added after the first two (see text).}
\label{tab:synthetic}
\setlength{\tabcolsep}{4pt}
\resizebox{\linewidth}{!}{%
\begin{tabular}{l c c c}
\toprule
Metric (test days 21--30) & Isolation Forest & LOF ($k=20$, novelty) & Rolling z-score \\
\midrule
Flag rate (nominal 0.010) & $0.010 \pm 0.004$ [0.006, 0.014] & $0.066 \pm 0.027$ [0.028, 0.098] & $0.010 \pm 0.001$ [0.008, 0.012] \\
Precision & $0.48 \pm 0.16$ [0.27, 0.66] & $0.04 \pm 0.02$ [0.02, 0.07] & $0.77 \pm 0.01$ [0.76, 0.78] \\
Recall & $0.52 \pm 0.07$ [0.44, 0.62] & $0.29 \pm 0.04$ [0.23, 0.32] & $0.88 \pm 0.02$ [0.86, 0.91] \\
$F_1$ & $0.49 \pm 0.09$ [0.33, 0.57] & $0.07 \pm 0.03$ [0.04, 0.11] & $0.82 \pm 0.01$ [0.81, 0.83] \\
Average precision & $0.54 \pm 0.07$ [0.43, 0.63] & $0.05 \pm 0.02$ [0.02, 0.07] & $0.91 \pm 0.02$ [0.89, 0.94] \\
\midrule
Cohen's $\kappa$, IF vs LOF flags & \multicolumn{2}{c}{$0.008 \pm 0.005$} & \\
\bottomrule
\end{tabular}}
\end{table}

Isolation Forest kept its flag rate near the nominal 1\% on unseen days and recovered about half of the injected anomalies at about half precision. LOF flagged between 2.8\% and 9.8\% of test readings, so the threshold set by contamination on the training data did not carry over to new data in these runs, and its average precision was about five times the base rate against about sixty times for Isolation Forest. In the post-hoc paired bootstrap, the 95\% interval for the AP difference (Isolation Forest minus LOF) excluded zero in every seed, with bounds between 0.27 and 0.66. The two detectors' flags were close to independent ($\kappa < 0.02$). We checked whether calendar features that take new values in the test period (the split crosses from January into February) explained the LOF over-flagging; removing the three month features left the pattern in place for the two seeds tested, and we have not isolated the cause.

\begin{figure}[t]
\centering
\includegraphics[width=\linewidth]{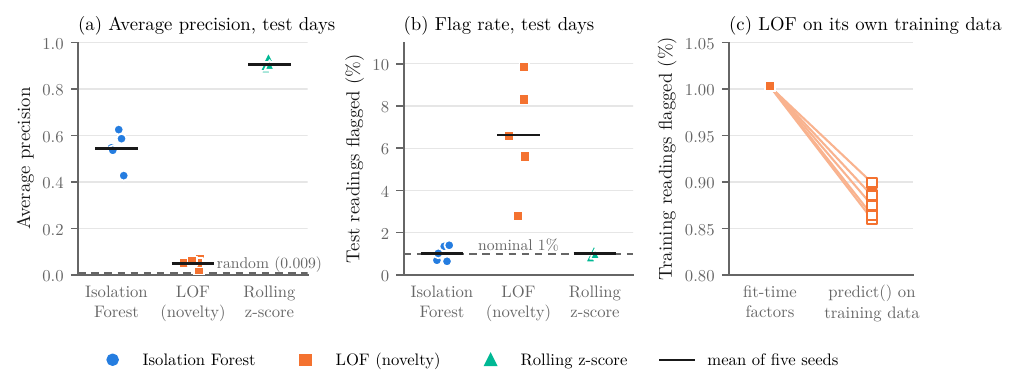}
\caption{Per-seed results of the synthetic evaluation (five seeds; black bars are means). (a) Average precision on test days; the dashed line is the AP of a random scorer, equal to the base rate. (b) Share of test readings flagged; the dashed line is the 1\% set by contamination. (c) LOF flag rate on its own training days from fit-time outlier factors (filled) and from \texttt{predict()} (open), joined by seed.}
\label{fig:synthetic}
\end{figure}

The rolling z-score outperformed both learned detectors on every metric and in every seed, at the same flag rate as Isolation Forest. The injected anomalies are single-minute departures from the recent level of active power, which is exactly what that score measures. On this data, then, the evidence favours the simplest detector, and a case for Isolation Forest would need anomalies that a single-channel threshold misses, such as unusual combinations of sub-meter shares or shifts in daily routine.

\begin{figure}[t]
\centering
\includegraphics[width=\linewidth]{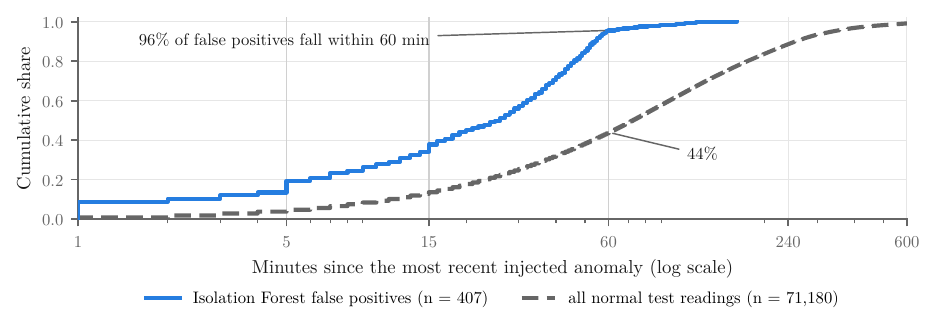}
\caption{Cumulative distribution of the time since the most recent injected anomaly, for Isolation Forest false positives and for all normal test readings, pooled over five seeds. Vertical lines mark the lag lengths (1, 5, 15 and 60 minutes). Most false positives follow an anomaly within the hour that the features look back over.}
\label{fig:spillover}
\end{figure}

Point labels understate what Isolation Forest finds. A post-hoc check showed that 389 of its 407 false positives across the five seeds (96\%) fell within 60 minutes after an injected anomaly, against 44\% of all normal test readings (Figure~\ref{fig:spillover}). The steepest rise is between 15 and 60 minutes, the span of the longer lag and rolling windows. Lag, rolling and difference features carry an anomaly forward for up to an hour, so the detector flags its echo. Precision measured per event, rather than per minute, would be higher; we did not compute it.

On the training days, LOF's \texttt{predict} flagged 0.86\%--0.87\% of rows in every seed, against 1.00\% from the fit-time outlier factors. Scoring a novelty-mode LOF on its own training data therefore lost about one in seven of the flags it should have produced. The registry's UCI figure of 0.81\% is lower in the same direction, by about one in five (Section~\ref{sec:audit}).

These anomalies are isolated one-minute spikes and dropouts, which are easier to detect than drifts, faults that develop over hours, or changes in routine. The results show that the pipeline separates that kind of anomaly from normal synthetic load. They do not estimate detection on real homes.

\section{Audit of claims against code}
\label{sec:audit}

The project went through three reviews: a security review before deployment (Phase S, August 2026), the deployment itself (Phase A), and a re-verification of the deployed state (Phase R, November 2026). Phase S fixes were made one commit per finding, and every fix except the documentation item has regression tests. Each behaviour-changing fix in Phase R came with a test that fails on the code it replaced. The records are committed in the repository under \texttt{docs/}.

\subsection{Security findings}
Table~\ref{tab:security} lists the eight Phase S findings. Two were rated high. The first was a fail-open integrity check: the loader verified a model's digest only when the registry recorded one, and the production entry recorded none, so the model was unpickled unverified. The second was the dashboard, which read the database directly and ran the LLM agent in process, bypassing the API key, while the agent exposed a tool that could start model retraining. Phase R later found a second, unused loader that read the last registry entry by array position without any integrity check, and removed it.

\begin{table}[t]
\centering
\small
\caption{Phase S security findings, all fixed before deployment.}
\label{tab:security}
\begin{tabularx}{\linewidth}{c l Y Y}
\toprule
\# & Severity & Finding & Fix \\
\midrule
1 & High & Model unpickled with integrity check skipped (no digest recorded) & Fail closed on missing or mismatched digest; digests backfilled \\
2 & High & Dashboard bypassed API key; agent could trigger retraining & Retrain tool removed; shared-secret gate; dashboard kept off the tunnel \\
3 & Medium & Rate limiter keyed on socket address, so all tunnel traffic shared one bucket; heavy reads unlimited & Key on \texttt{CF-Connecting-IP}; limits on three endpoints \\
4 & Low & Non-ASCII API key returned 500 & Compare bytes; return 403 \\
5 & Low & Auto-reload enabled in entry point & Off by default \\
6 & Low & Undeclared runtime dependency & Declared \\
7 & Low & \texttt{latest\_version} pointed at 2.0 while 1.0 was served & Pinned to served entry; test enforces it \\
8 & Info & Stale documentation references & Confirmed resolved \\
\bottomrule
\end{tabularx}
\end{table}

The limiter fix depends on Cloudflare being the only ingress, because Cloudflare sets \texttt{CF-Connecting-IP} and strips client-supplied copies. If the API were reachable another way, a client could set the header and evade the limit. Limiter state is held in memory in one process and resets on restart.

\subsection{Discrepancies between documentation and code}
Table~\ref{tab:discrepancies} lists eight discrepancies. D1 was found in July 2026, D2--D6 in Phase R, and D7 and D8 while preparing this paper. D2, D6 and D8 changed results that had been reported, and D7 affects the training data of the served model.

\begin{table}[t]
\centering
\small
\caption{Discrepancies between what the project documented and what the code did.}
\label{tab:discrepancies}
\begin{tabularx}{\linewidth}{c Y Y Y}
\toprule
ID & Documented & Actual behaviour & Effect and fix \\
\midrule
D1 & Isolation Forest v1.0 in production & Loader fell back to the last registry entry, LOF v2.0 & Wrong model served. Explicit \texttt{deployed} flag; API reports model version; test fails if version and flag disagree \\
D2 & LOF flags 0.81\% of training rows, ``comparable'' to IF & Novelty-mode LOF scored on its own training data & Figure was an artefact (Section~\ref{sec:synthetic}). Training rows now scored from fit-time outlier factors; README rewritten \\
D3 & \texttt{--sample-frac} subsamples for faster runs & Sampled raw minutes before feature engineering & Lags and windows computed across random gaps. Sampling moved after feature construction \\
D4 & Site mismatch gives an empty result & API returned 404 and the CLI raised an error, neither naming the cause & Replayer gained \texttt{--site-id}; error lists sites present \\
D5 & Health check reports database access & Reported a missing database as accessible and created an empty file & Read-only connection; requires the \texttt{readings} table \\
D6 & README: ``full stack runs comfortably on a Pi'', ``feature engineering matters more than model choice'' & Only the API was profiled; no ablation exists & Claims limited to measured evidence \\
D7 & Training code: features built on ``the full, contiguous series'' & Ingest skips rows with missing values; lags and windows count rows, not minutes, so they span gaps & \textbf{Open.} After a day-long gap, the ``1-minute'' lag is a reading from 24 hours earlier. Fix: reindex to a regular minute grid before feature construction, or drop rows whose windows cross a gap \\
D8 & Results report: 54.3\,$^\circ$C ``under load'' & Single reading taken after the benchmark, with the API idle & \textbf{Open} in the repository report; reported here as an idle reading\\
\bottomrule
\end{tabularx}
\end{table}

D1 is the case Sculley et al.\ warn about~\cite{sculley2015debt}: a default meant for old registries decided which model ran, and nothing in the responses said which model had produced the scores. The fix makes the choice explicit and adds the model version to every scoring response. D2 shows how a plausible number can come from the wrong method: a rate of 0.81\% is close enough to the nominal 1\% to look like a property of the model. The training-time cost comparison is affected as well. The recorded LOF time of about 32 hours included two extra neighbour-search passes over 2 million rows for in-sample scoring, and it has not been re-measured with the corrected method. The recorded 33 seconds for Isolation Forest and 32 hours for LOF therefore show an order-of-magnitude gap, not an exact ratio. Both models were trained on 24 and 25 February 2026, in Docker on an HP ZBook Power G9 laptop (Intel Core i7-12700H with 20 logical CPUs, 32~GB of RAM, Windows~11 Enterprise). The scikit-learn version used for training was not recorded; the serving container on the Pi runs 1.9.0.

D7 was confirmed by building features for a four-day series with one day removed: at midnight after the gap, the 1-minute lag held the reading from 24 hours and 1 minute earlier, and the 1-minute difference compared those two readings. The UCI data have about 26{,}000 missing minutes, with gaps such as one on 28 April 2007~\cite{hebrail2012uci}, so up to 1{,}440 training rows after each gap carry window features that mix readings from either side of it. We have not measured how many rows are affected or how much the served model changes when they are corrected. The API has the same weakness for submitted batches with gaps, since it does not check that timestamps are consecutive.

The reviews also caught an automated code-review suggestion that would have weakened the tests. A proposed rate-limit test sent 11 requests to \texttt{/score}, a path that does not exist and returns 404, against a limit of 30, so it would have passed without reaching the limiter. The committed tests send one request more than each limit to the real endpoints and assert a 429 on the last.

At the end of Phase R the suite had 227 passing tests with 89.6\% line coverage.

\section{Discussion}
\label{sec:limits}

\subsection{What the measurements support}
A Raspberry Pi~5 can host the API with the UCI-trained Isolation Forest, integrity-checked loading and per-client rate limits, at tens of milliseconds per day-long batch and a few percent of its memory. The labelled synthetic runs show that, at default settings and with this feature set, Isolation Forest recovers isolated spikes and dropouts far better than LOF and keeps a stable flag rate on unseen days. They also show that a rolling z-score does better than both on such anomalies, so the synthetic data give no reason to prefer a learned model. The audit shows that a small project, built and documented by one person, carried a served-model error, a methodological error in a reported metric and a fail-open security control at the same time. Each was found by checking documented claims against live code, and the six fixed so far each have a test. The seventh and eighth were found the same way while this paper was being written.

\subsection{Checks that would have caught these findings earlier}
Each discrepancy maps to a check that is cheap to add to a small deployment.
\begin{itemize}
  \item Put the model version in every scoring response and test that it matches the registry entry marked as deployed (D1).
  \item Never score a novelty-mode LOF on its fitting data; test that training-set flag rates come from fit-time outlier factors (D2).
  \item Sample, split or subsample only after time-dependent features are built, and test that window features are unchanged by subsampling (D3).
  \item Check that timestamps are consecutive before computing lags and windows, both in training and in the API (D7).
  \item Make every security check fail closed, and test the failure path: a missing digest must stop the load (Finding 1).
  \item Write limiter tests against real routes, with one request more than the limit, and assert the refusal.
  \item Record the conditions of every measurement with the number, and commit the script that produced it (D8, and the latency benchmark that was run inline).
\end{itemize}

\subsection{Limitations}
\begin{itemize}
  \item \textbf{Synthetic data on the device.} The on-device runs scored synthetic readings with a model trained on the UCI household. Latency and memory depend on batch size and feature count, not on the values, but the scores and the base-load profile from those runs describe no real home.
  \item \textbf{One household, one period.} The UCI data come from one house near Paris recorded in 2006--2010. Appliances, tariffs and occupancy patterns differ from those of a UK home in 2026, which is the setting EcoHome models.
  \item \textbf{No labelled real anomalies.} Detection quality on real data is unknown. The synthetic anomalies are simple point events.
  \item \textbf{Single measurement session.} Latency comes from one session of 50 runs on one device, without recorded ambient temperature or cooling. Temperature under sustained load was not measured. Repeated sessions, with ambient and load temperatures recorded, would give a spread across conditions.
  \item \textbf{Gaps in the training data.} The served model was trained with window features that span missing periods (D7). Its effect on the model is unmeasured.
  \item \textbf{Warm-up.} The 24-hour rolling features leave the first 719 minutes of any batch unscored, so a client that wants scores for a full day must send the preceding 12 hours as well.
  \item \textbf{LOF on real data.} The corrected LOF flag rate and its agreement with Isolation Forest on the UCI data have not been recomputed, because the data and model files are held on a separate machine.
  \item \textbf{No user evaluation.} The dashboard and the LLM agent have not been evaluated with users.
\end{itemize}

\subsection{Next steps}
Five pieces of work would change what can be claimed. First, fixing D7 and retraining would remove a known defect from the served model's training data. Second, ingesting a UK household's readings, with occupant-confirmed events as labels, would give a detection estimate on real data. Third, re-running the corrected LOF comparison on a documented subsample of the UCI data would replace the withdrawn figure. Fourth, evaluating against anomalies that a single-channel threshold cannot catch, with the z-score kept as a baseline, would test whether the learned model earns its cost. Fifth, connecting the base-load endpoint to EcoHome's scheduler requires agreeing units, slot granularity and the definition of base load, since the current estimator subtracts whole sub-meter channels that include some always-on appliances.

\section*{Availability}
Source code, schemas, the security review, the deployment report and the Phase R state check are at \url{https://github.com/ToluPeazy/smart-lite-insight}, commit \texttt{c363a10}, under the MIT licence. Trained model files are not in the repository; their SHA-256 digests are in \texttt{models/registry.json}. The on-device latency benchmark, the synthetic evaluation scripts and their per-seed output are ancillary files of this paper.

\section*{Competing interests}
The author is a co-author of the EcoHome preprint~\cite{jonah2026ecohome}, which this work is designed to feed. No results from EcoHome are reported here.

\section*{Funding}
This work received no specific funding.

\section*{Use of AI tools}
AI assistants (Claude, ChatGPT and Gemini) helped with code review, the security and state audits, and drafting this paper; ResearchRabbit was used for literature discovery. The author reviewed every code change, ran the experiments reported here from the published scripts, and checked each claim in this paper against the repository and the cited sources, and takes responsibility for the content.

\bibliographystyle{unsrtnat}
\bibliography{refs}

\end{document}